%% file: neurips_2026.tex
\documentclass{article}

\PassOptionsToPackage{numbers,sort&compress}{natbib}
 \usepackage[preprint]{neurips_2026}

\usepackage[utf8]{inputenc} 
\usepackage[T1]{fontenc}    
\usepackage{hyperref}       
\usepackage{url}            
\usepackage{booktabs}       
\usepackage{amsfonts}       
\usepackage{nicefrac}       
\usepackage{microtype}      
\usepackage{xcolor}         
\usepackage{amsmath} 
\usepackage{graphicx}

\newcommand{\vk}{\boldsymbol{k}}
\newcommand{\vq}{\boldsymbol{q}}
\newcommand{\vvvv}{\boldsymbol{v}}
\newcommand{\vu}{\boldsymbol{u}}
\newcommand{\vx}{\boldsymbol{x}}
\newcommand{\vy}{\boldsymbol{y}}

\definecolor{c7}{HTML}{6C7869}
\definecolor{c6}{HTML}{FBE7B4}
\definecolor{c5}{HTML}{9B5353}
\definecolor{c1}{HTML}{586770}
\definecolor{c4}{HTML}{2a4a67}
\definecolor{c3}{HTML}{6d2a58}
\definecolor{c2}{HTML}{34142a}

\newcommand{\head}[1]{\vspace{1.7mm}\noindent{{\textcolor{c4}{\bf #1.}}}}

\newcommand{\M}{\mathcal{M}}

\usepackage{pifont}%
\newcommand{\method}{\textsc{Clio}} 
\title{\method: Long Video Generation with Memory Caching}

\author{%
  Arshia Izadyari$^{1}$\thanks{Equal contribution.}\quad
  Alireza Mirrokni$^{1}$\footnotemark[1]\quad
  Sadegh Mohammadian$^{1}$\footnotemark[1]\quad
  Ali Najar$^{1}$\footnotemark[1]\quad
  Ali Behrouz$^{2}$ \\[6pt]
  $^{1}$Independent Researcher \quad
  $^{2}$Cornell University \\[2pt]
  \texttt{\{izdyaria, alirezamirrokni28, sadegh803211, anajar13750\}@gmail.com} \\
  \texttt{alibehrouz@cs.cornell.edu}
}

\begin{document}

\maketitle

\begin{abstract}
Long video generation requires models to maintain visual fidelity, temporal coherence, and semantic consistency across many scenes. Diffusion Transformers provide strong generative backbones, but scaling them to long durations remains difficult because full attention over the entire video history is prohibitively expensive.
Recent approaches based on neural memories offer a more scalable alternative, yet they can still struggle to retain and reuse relevant information from earlier video segments, leading to degraded coherence over long horizons.
Motivated by this gap, We present \method{}, a scalable framework for long video generation that enhances neural memories with a caching mechanism. \method{} caches compact representations of video context at segment boundaries and retrieves relevant cached memories when generating segments. By integrating these retrieved memories with the online memory state, the model reuses long-range information without attending to all past tokens.
Combining local self-attention for short-range visual detail with cached neural memories for long-range consistency, \method{} enables efficient long video generation while better preserving temporal and semantic coherence across distant scenes.
\end{abstract}

\section{Introduction}\label{sec:intro}

Video generation has rapidly moved from a research prototype to a widely used creative technology.
Modern text-to-video systems can synthesize visually rich clips from natural-language prompts, enabling new workflows for filmmaking, advertising, education, simulation, and interactive content creation.
Large-scale models such as Sora~\citep{brooks2024video}, Lumiere~\citep{bartal2024lumiere}, VideoPoet~\citep{kondratyuk2024videopoet}, CogVideoX~\citep{yang2025cogvideox}, and Movie Gen~\citep{polyak2024moviegen} have shown that scaling generative models over video data can produce increasingly realistic motion, scenes, and camera trajectories.
At the same time, the practical use of video generation is creating a new demand: users do not only want isolated short clips, but longer videos with persistent characters, stable environments, and coherent storylines.
This marks a new stage for video generation, where the central challenge is no longer only generating high-quality frames, but maintaining consistency over long temporal horizons.

Long video generation is difficult because video is inherently a long-context medium.
Unlike a short clip, a long video must remember what has already happened: a character introduced in the first scene should keep the same identity later, an object should not disappear or change shape without reason, and the layout of an environment should remain compatible across camera movements and scene transitions.
This requires visual fidelity, temporal consistency, semantic coherence, and story-level continuity across many segments~\citep{villegas2023phenaki,wang2024lingen,dalal2025oneminute}.
In this sense, long video generation is fundamentally a memory problem: the model must not only generate the next frames, but also retain and reuse relevant information from distant parts of the video.

Most video generators are built on attention-based architectures.
Diffusion Transformers represent videos as sequences of latent spatiotemporal tokens and model their dependencies through self-attention~\citep{peebles2023scalable,yang2025cogvideox,polyak2024moviegen}.
This design is powerful because attention can directly compare tokens across space and time, which helps preserve detailed visual relationships.
However, the same mechanism becomes a bottleneck when the context grows.
The cost of global self-attention scales quadratically with sequence length, and videos quickly produce extremely long token sequences as resolution, frame rate, and duration increase~\citep{wang2024lingen,dalal2025oneminute}.
As a result, many attention-based video generators operate over a relatively small temporal context, making it difficult to scale them to long videos without reducing resolution, shortening context, or using expensive approximations.

\begin{figure}[t]
    \centering
    \includegraphics[width=\linewidth]{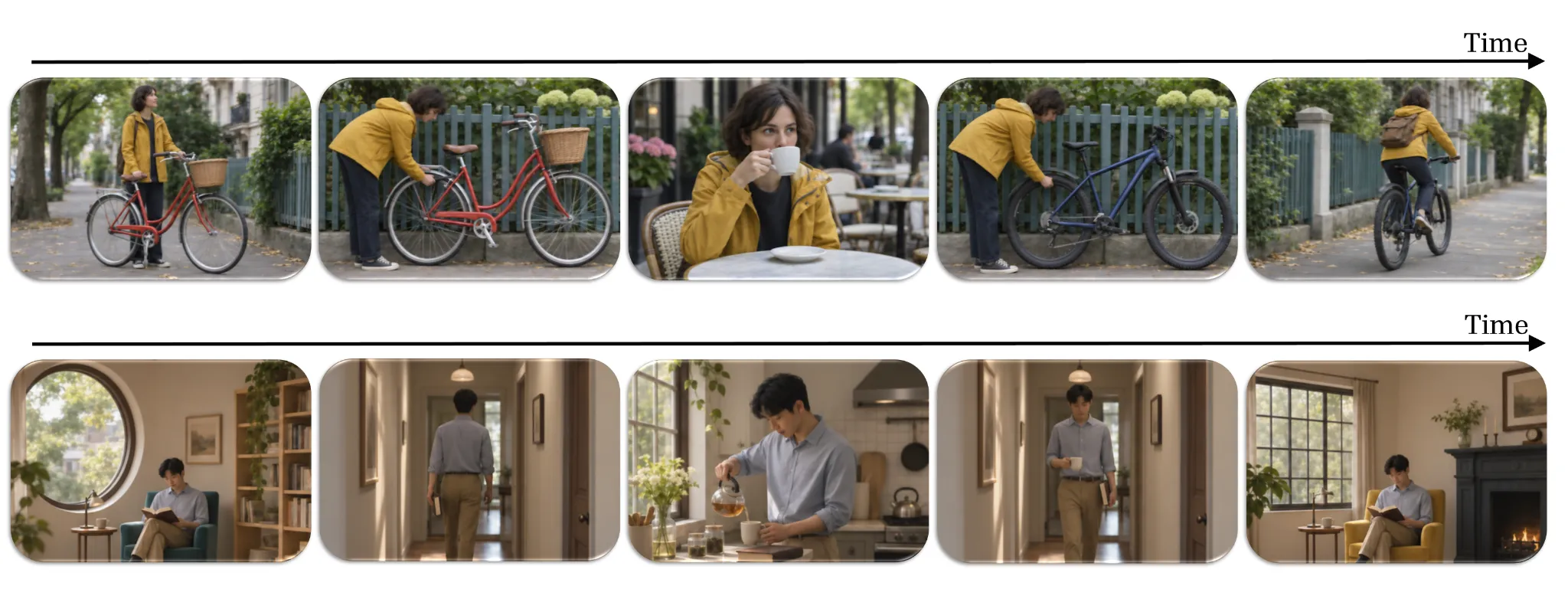}
    \caption{
    Illustration of long-range inconsistency in video generation.
    In the top sequence, the bicycle changes in color and structure between scenes 2 and 4, demonstrating a failure to preserve object identity across distant frames.
    In the bottom sequence, the appearance and layout of the living room change between scenes 1 and 5, indicating a loss of long-term scene memory.
    These illustrative examples motivate \method{}, which caches and retrieves segment-level memories to improve consistency over long horizons.
    }
    \label{fig:Example}
\end{figure}

To move beyond this short effective context, recent work has explored several directions.
One line of work keeps the attention-based paradigm but makes attention more selective or structured.
For example, long-video systems based on chunking and streaming generation~\citep{henschel2024streamingt2v}, longer-context adaptation~\citep{guo2025lct}, block-wise attention~\citep{zhang2025sta,ding2025efficientvdit}, and spatiotemporal sparsity~\citep{xi2025sparsevideogen,yang2025longlive} reduce the cost of attending over long histories by limiting which tokens or segments interact with each other.
Complementarily, Mixture-of-context approaches similarly reinterpret long video generation as a retrieval problem, where each query attends only to selected context chunks rather than the full history~\citep{cai2025mixture,jia2025moga}.
These methods make long-context attention more practical, but they still remain tied to attention-style context access and can become expensive as videos grow to minute-scale or beyond.

Another line of work replaces global attention with recurrent or linear-time memory mechanisms.
Linear attention processes sequences through recurrent feature-map updates~\citep{katharopoulos2020transformers}, state-space models use structured recurrent dynamics with selective updates~\citep{gu2023mamba,dao2024transformers}, and gated delta models combine associative delta-rule updates with gating mechanisms~\citep{yang2024parallelizing,yang2025gated}.
Together, these architectures process long sequences through compact states whose updates scale linearly with sequence length.
In video generation, this idea is especially attractive: instead of attending to all past video tokens, the model can carry information forward through a memory state.
Recent long-video generators based on Test-Time Training (TTT) layers~\citep{dalal2025oneminute} and linear-complexity blocks~\citep{wang2024lingen} show that recurrent or recurrent-like neural memories can make much longer video contexts computationally tractable.
This continues a long history of recurrent video modeling, including LSTM-based video representation learning~\citep{srivastava2015unsupervised}, ConvLSTM models for spatiotemporal prediction~\citep{shi2015convolutional}, recurrent motion-content decomposition~\citep{villegas2017decomposing,tulyakov2018mocogan}, and predictive recurrent memories such as PredRNN and Eidetic 3D LSTM~\citep{wang2017predrnn,wang2018predrnn,wang2019eidetic}.
More recent neural-memory models further increase the expressive power of recurrent states by allowing the memory itself to be a learned function or an inner model updated at test time~\citep{sun2024learning,behrouz2024titans}.

This reveals a central irony.
Modern RNN-like and linear recurrent memories make long video generation scalable precisely because they do not store all past tokens.
They compress the history into a fixed-size evolving state, avoiding the quadratic cost that prevents Transformers from scaling to very long contexts.
Yet this same fixed-size memory can become the reason long videos lose consistency.
As the video becomes longer, the memory must absorb more characters, objects, layouts, motions, and story events into the same bounded state.
Important details from earlier scenes may be overwritten, diluted, or compressed away~\citep{behrouz2026memorycachingrnnsgrowing}.
The result is a familiar failure mode in long video generation: a character's appearance drifts, objects change across scenes, backgrounds become inconsistent, or later shots no longer respect earlier visual context (Figure~\ref{fig:Example}).
In other words, recurrence solves the scalability problem, but its fixed memory creates a new bottleneck for long-range consistency.

This observation motivates \method{}, a memory-cached neural framework for long video generation.
Rather than compressing the entire video history into a single evolving state, \method{} caches compact neural memory checkpoints at segment boundaries.
When processing a later segment, the model selectively retrieves relevant cached memories and combines them with the current online memory, allowing earlier visual and semantic context to re-enter the generation process without full-history attention.
As illustrated in Figure 2, \method{} replaces one fixed-size recurrent memory with a growing collection of reusable segment-level memories.

From our perspective, memory caching~\citep{behrouz2026memorycachingrnnsgrowing} provides a natural middle ground between attention and recurrence.
Standard recurrent models have linear complexity but fixed effective memory, while full attention has growing memory but quadratic cost.
\method{} interpolates between these extremes by allowing the effective memory to grow with video length through cached segment memories, while keeping retrieval controlled through sparse routing.
These cached memories allow the model to retrieve compressed representations of relevant past segments rather than relying exclusively on a single evolving memory state, improving its ability to preserve visual and semantic information across distant segments.



\begin{figure}[t]
    \centering
    \includegraphics[width=\linewidth]{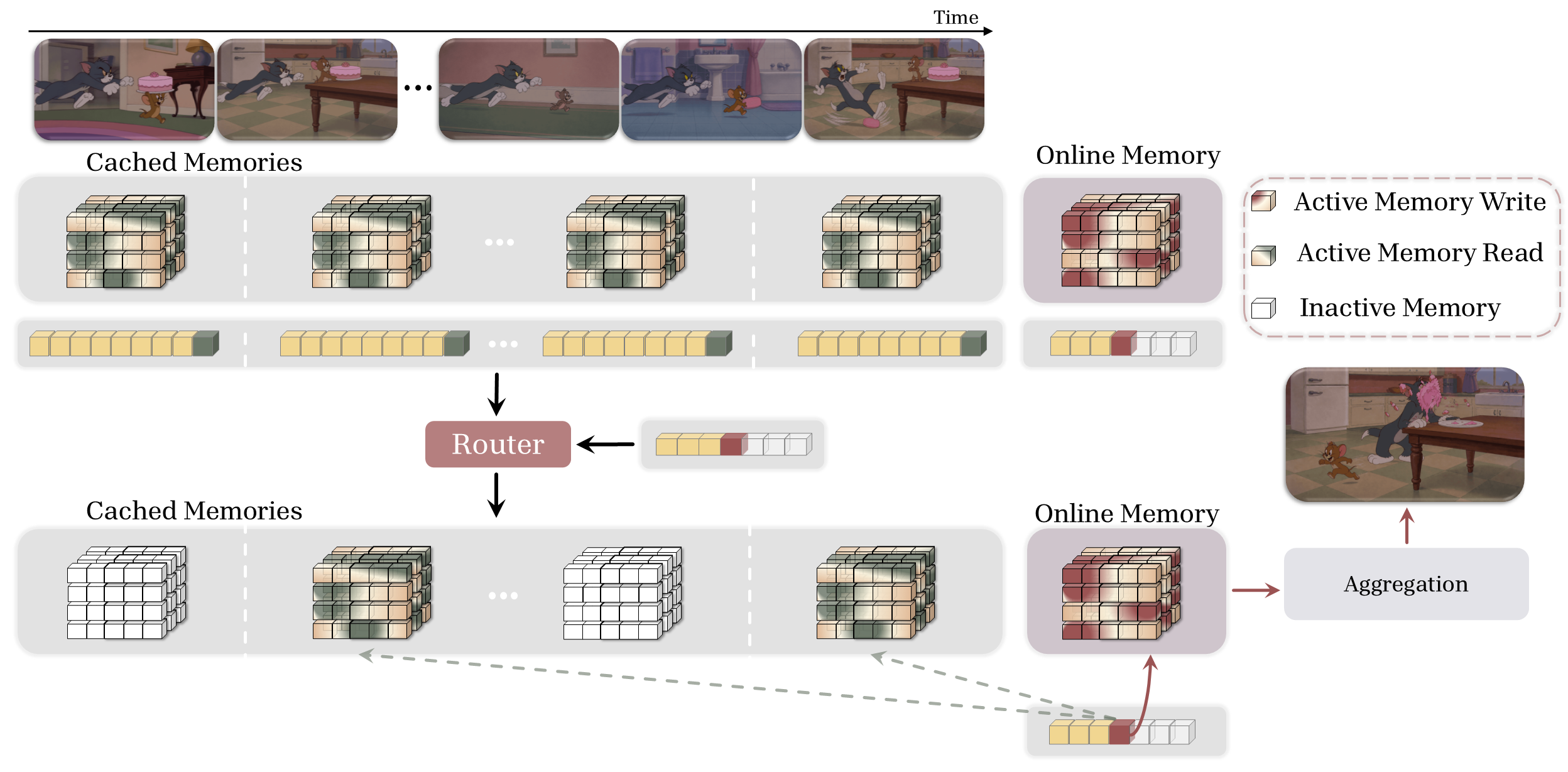}
    \caption{
    Overview of \method{}. A long video is processed as a sequence of temporal segments, where each processed segment writes its final neural memory state into a cache. For a new segment, the model maintains an online memory for the current context and uses a router to select relevant cached memories from previous segments. The retrieved memories are aggregated with the online memory, allowing distant visual and semantic information to be reused without attending to the full video history. Active memory writes and reads determine which parts of the memory are updated or accessed, while inactive memory entries remain cached for future retrieval.
    }
    \label{fig:CLIO}
\end{figure}

\section{Related Work}
\head{Long video generation}
Long video generation has emerged as a distinct challenge in text-to-video synthesis, requiring models to maintain character identity, scene layout, object states, and event continuity across temporally distant shots. Recent methods address this challenge by extending temporal context, improving cross-shot conditioning, or reducing the computational cost of long-range dependencies.

One line of work stays within the attention-based paradigm.
StreamingT2V generates videos autoregressively over chunks with short- and long-term modules~\citep{henschel2024streamingt2v}, while Long Context Tuning adapts pretrained single-shot generators to longer context windows~\citep{guo2025lct}.
Other methods improve efficiency through structured or sparse attention, including Sliding Tile Attention~\citep{zhang2025sta}, Efficient-vDiT~\citep{ding2025efficientvdit}, Sparse VideoGen~\citep{xi2025sparsevideogen}, and LongLive~\citep{yang2025longlive}.
Retrieval-style approaches such as Mixture of Contexts further reduce full-history attention by selecting relevant past context~\citep{cai2025mixture}.

Another direction targets cross-shot consistency more directly.
Video Storyboarding shares generation features across shots to improve character persistence~\citep{atzmon2024multishot}, while ShotAdapter uses shot-transition conditioning and shot-specific masking for coherent scene changes~\citep{kara2025shotadapter}.

A complementary direction improves scalability with recurrent or linear-complexity modeling.
For example, LinGen replaces quadratic attention blocks with linear-complexity hybrid modules~\citep{wang2024lingen}.
Such methods reduce long-sequence cost,
 but they also raise a central question: how can compact recurrent states retain the fine-grained visual and semantic information needed for later shots? This question motivates recent work on more expressive memory mechanisms, which we discuss next through the lens of test-time memorization.

\head{Test-time memorization}
Test-time memorization studies how a model can store information from the current sequence during inference, rather than relying only on fixed parameters learned during training. This idea has roots in fast-weight and associative-memory models, where rapidly updated parameters act as temporary memory of recent context~\citep{ba2016fastweights}, and in self-referential architectures whose weights can modify themselves at runtime~\citep{irie2022srwm}. Recent theory makes this connection explicit: test-time regression casts sequence modeling as memorization followed by retrieval, and shows that linear attention, state-space models, fast-weight programmers, and even softmax attention can be interpreted within a common associative-memory framework~\citep{wang2025testtimeregression}. From this viewpoint, long-context modeling depends not only on architecture design, but also on how memory is written, stored, and queried online.

This perspective has recently become operational in neural sequence models. TTT layers make the hidden state itself a learnable model updated by self-supervised learning on the test sequence, yielding a more expressive memory than conventional recurrent states~\citep{sun2024learning}. Titans extends this direction with a dedicated neural long-term memory module that learns when to memorize, forget, and retrieve historical context~\citep{behrouz2024titans}, while Memory Caching increases recurrent memory capacity by storing checkpoints of past memory states and selectively reusing them later~\citep{behrouz2026memorycachingrnnsgrowing}. These developments are especially relevant to long video generation because they decouple long-range recall from full-history attention.

Closest to our setting, \citet{dalal2025oneminute} introduce test-time training for long text-to-video synthesis by inserting TTT layers into a pretrained video Diffusion Transformer. Instead of attending to the full generated history, their model uses local attention within short temporal segments and continuously updated neural memory states to propagate information across longer durations. This demonstrates that neural memories can support minute-scale generation without the quadratic cost of full-history attention.

However, this design still treats memory as a single evolving state, forcing earlier visual details, object states, and semantic cues to be compressed into a bounded representation that is repeatedly overwritten by newer content. This makes long-range recall implicit and fragile, especially when later shots need to recover specific information from much earlier segments rather than a general summary of the past. Our method addresses this gap by externalizing neural memories at the segment level: we cache neural memories from previous segments and selectively retrieve them when relevant to later generation. This turns memory from a transient recurrent state into a reusable long-range resource, enabling more precise temporal consistency while preserving the scalability advantages of memory-based long video generation.

\input{method}

\section{Experiments}
In our experiments, we perform evaluations on the performance of our model and compared to baselines on two standard benchmarks in the literature for long video generation.  



\head{Baselines} As for the baseline, we effectively replace our memory module with one of the following sequence models:

\begin{itemize}
    \item \textbf{Titans$^*$~\cite{behrouz2024titans}:} A recent long-context architecture that augments attention with a neural long-term memory module whose parameters are updated at test time via a surprise-based gradient rule, allowing it to compress information from arbitrarily long histories.
    \item \textbf{DeltaNet~\cite{schlag2021linear}:} A linear-attention variant that maintains a recurrent key--value state updated by the delta rule, enabling associative recall while preserving sub-quadratic complexity in sequence length.
    \item \textbf{TTT~\cite{sun2023learning}:} Test-Time Training replaces the recurrent hidden state with a small parametric model (e.g., a linear layer or two-layer MLP) whose weights are updated by self-supervised gradient descent on the input stream during the forward pass, effectively turning the hidden state itself into a learnable model.
\end{itemize}

\head{Dataset: VBench-Long} We evaluate on the prompt suite from VBench-Long~\cite{huang2024vbench, zheng2025vbench2, huang2025vbench11}, which provides $946$ prompts spanning diverse content categories (animals, architecture, food, human activity, lifestyle, plants, scenery, vehicles) and tailored sub-suites for each of its $16$ evaluation dimensions. Following the official protocol, we generate $5$ videos per prompt with different random seeds and report both per-dimension and aggregate scores. To assess long-horizon generation, every clip is extended to approximately one minute ($\approx$$\,$1{,}440 frames at 24\,fps) at a resolution of $720{\times}480$, an order of magnitude longer than the short clips for which the prompts were originally designed. Metrics are:
\begin{itemize}
    \item \textbf{Total Score:} Overall summary score on VBench, computed as a weighted average of Quality Score and Semantic Score.
    \item \textbf{Quality Score:} Weighted average of seven video-quality dimensions: subject consistency, background consistency, temporal flickering, motion smoothness, aesthetic quality, imaging quality, and dynamic degree.
    \item \textbf{Semantic Score:} Weighted average of video--text consistency dimensions, including object class, multiple objects, human action, color, spatial relationship, scene, appearance and temporal style, and overall consistency.
    \item \textbf{Subject Consistency:} Stability of the foreground subject's appearance across frames, measured by the average DINO feature similarity between frames throughout the video.
\end{itemize}

\head{Dataset: LoCoT2V} To further evaluate long-horizon and narrative-rich generation, we report results on LoCoT2V-Bench~\cite{zheng2025locot2v}, a recent benchmark designed specifically for long-form text-to-video generation under complex prompts. In contrast to short-clip suites, its prompts are constructed from real-world videos and carry hierarchical metadata such as character settings, scene transitions, camera behaviors, and event dynamics, making them well-suited for assessing minute-scale outputs.

\subsection{Results} 
The results for quantitative comparison on VBench-Long are reported in \autoref{tab:vbench-long}.
Our model achieves the best performance across all reported metrics compared to the baselines.
These improvements suggest that the ability to directly retrieve information from cached memories helps the model better preserve visual and semantic consistency in long video generation.

\begin{table}[t]
\centering
\caption{Quantitative comparison on VBench-Long. Values for the CogVideoX1.5-5B baseline are reported on the official VBench-Long leaderboard~\cite{huang2024vbench}. Our method (\textbf{Clio}) and the other sequence-model variants replace the memory module while keeping the rest of the architecture fixed.}
\label{tab:vbench-long}
\setlength{\tabcolsep}{6pt}
\renewcommand{\arraystretch}{1.15}
\begin{tabular}{lcccc}
\toprule
Method & Total Score $\uparrow$ & Quality Score $\uparrow$ & Semantic Score $\uparrow$ & Subject Consistency $\uparrow$ \\
\midrule
CogVideoX1.5-5B & 82.01 & 82.72 & 79.17 & 96.56 \\
\midrule
TTT             & 82.09 & 82.83 & 79.15 & 96.79 \\
DeltaNet        & 82.14 & 82.80 & 79.52 & 96.75 \\
Titans$^*$          & 82.83 & 83.73 & 79.24 & 97.03 \\
\textbf{Clio (Ours)} & \textbf{83.21} & \textbf{84.02}
                    & \textbf{79.98} & \textbf{97.54} \\
\bottomrule
\end{tabular}
\end{table}

We then perform experiments on LoCoT2V benchmark and evaluate the models performance with respect to perceptual quality, text-video alignment, and the temporal quality of the video. These metrics are mainly:
\begin{itemize}
    \item \textbf{Perceptual Quality:} Frame-level visual fidelity, averaging aesthetic appeal (Aesthetic Predictor V2.5) and technical quality (DOVER++) over sampled frames.
    \item \textbf{Text-Video Alignment:} Faithfulness of the generated video to the input prompt, combining MLLM-based overall semantic similarity with fine-grained event-level matching (subject, setting, action, camera motion) penalized by event-order inversions.
    \item \textbf{Temporal Quality:} Motion and consistency in the time domain, aggregating dynamic degree, motion smoothness, temporal flickering, warping error, semantic consistency, transition smoothness, human action, and intra-/inter-event subject and background consistency.
\end{itemize}
The results are reported in \autoref{tab:locot2v}. The use of stronger memory updates can improve the performance. This result is expected as mainly the memory module is trying to compress the frames and so better memory management results in better understanding of the frames dynamics. On the other hand, Clio even outperform its base model, which is Titans$^*$. This superior performance indicates the need for growing memory, when we compress the frames. The caching technique help Clio to have direct access to the past blocks and so enhance its retrieval capabilities from the past. Therefore, Clio show the superior performance in all measures.

\begin{table}[t]
\centering
\caption{Quantitative comparison on LoCoT2V-Bench~\cite{zheng2025locot2v}. Scores follow the LoCoT2V-Eval protocol and are reported as percentages, where higher is better.}
\label{tab:locot2v}
\setlength{\tabcolsep}{6pt}
\renewcommand{\arraystretch}{1.15}
\begin{tabular}{lccc}
\toprule
Method & Perceptual Quality $\uparrow$ & Text--Video Alignment $\uparrow$ & Temporal Quality $\uparrow$ \\
\midrule
CogVideoX1.5-5B &  76.38 & 68.25 & 71.19\\
\midrule
TTT                       & 76.47 & 68.33 & 71.74 \\
DeltaNet                  & 76.55 & 69.06 & 72.02 \\
Titans$^*$                    & 76.98 & 69.38 & 72.37 \\
\textbf{Clio (Ours)}      & \textbf{77.41} & \textbf{71.26} & \textbf{73.82} \\
\bottomrule
\end{tabular}
\end{table}

\section{Conclusion}

We presented \method{}, a memory-cached framework for long video generation that stores segment-level neural memories and selectively retrieves them during later generation. By combining local self-attention with cached long-range memories, \method{} avoids full-history attention while improving temporal and semantic consistency across distant video segments. Our results suggest that memory caching is a promising direction for scaling video generation beyond short clips.

\head{Limitations} We now discuss the main limitations of our approach and outline future directions:

\begin{itemize}
    \item Unlike approaches whose long-video performance is constrained by fixed-size recurrent states or structural context limits, \method{} can in principle scale to much longer durations by expanding the memory cache. In practice, however, generating, storing, and evaluating very long videos is highly resource-intensive. As a result, our experiments are limited by the compute, memory, and storage resources available to us, as detailed in Appendix~\ref{app:compute}. Future work will study \method{} at larger temporal scales and under more extensive computational budgets.

    \item  The long-term neural memory in \method{} acts as a test-time memorizer, meaning that in-context information can be compressed into its parameters during generation. While this enables long-range recall, it may also introduce security, safety, privacy, and alignment challenges in some settings. Future work should investigate whether such long-term memories can store or expose sensitive, unsafe, or misaligned information, and develop mitigation strategies when these risks arise.
\end{itemize}

\bibliographystyle{plainnat}
\bibliography{Refrences}


\appendix

\section{Compute Resources}
\label{app:compute}
All our experiments were conducted on 4 NVIDIA A6000 GPUs with 48GB RAM.

\section{Social Impact}

Long video generation can broaden access to video production, support creative prototyping, education, simulation, and interactive media, and reduce the cost of producing coherent long-form visual content. By improving long-range consistency, \method{} may make generated videos more useful for applications that require persistent characters, stable environments, and coherent narratives.

However, these same capabilities may also increase risks. More coherent synthetic videos can make misinformation, impersonation, fabricated evidence, harassment, and non-consensual media more convincing. Long-video models may also reproduce biases in their training data, underrepresent certain groups, or affect creative labor markets by automating parts of visual storytelling. In addition, such models could be used to generate content that closely imitates copyrighted films, characters, artistic styles, or other protected creative works, raising concerns about attribution, consent, and intellectual-property misuse.

Because \method{} caches and retrieves segment-level memories, deployment should treat cached representations carefully, especially when user-provided, identity-related, or copyrighted reference content is involved. Practical safeguards include watermarking, provenance metadata, consent restrictions for identifiable people, copyright-aware data curation, content-safety filters, bias evaluation, and clear controls for deleting cached user context. Responsible use therefore requires evaluating not only video quality and coherence, but also privacy, misuse, representational harms, and copyright-related risks.




\end{document}

%% file: method.tex
\section{\method: Video Generation with Memory Caching}
\label{sec:method}
\begingroup
\setlength{\jot}{0.6em}

In this section, we present \method{}, a scalable architecture for long video generation that augments a pretrained video Diffusion Transformer with Titans$^*$ memory (no-momentum variant of Titan~\citep{behrouz2024titans}) and Memory Caching idea.
The model represents a video as an ordered sequence of temporal segments.
Within each segment, it preserves the local self-attention computation of the pretrained backbone, following the common design of Diffusion Transformer video generators~\citep{peebles2023scalable,dalal2025oneminute}.
Across segments, it maintains a neural memory module whose parameters are updated online and whose intermediate states are cached for subsequent retrieval.
This gives the model a growing set of compressed memories, while avoiding full self-attention over the entire video history.
An overview of \method{} is shown in Fig.~\ref{fig:CLIO}.

Our design follows two principles.
First, the pretrained Transformer should remain responsible for dense local interactions, since this is where the original video generator already provides strong local modeling.
Second, long-range communication should be handled by a memory mechanism whose capacity can grow with the number of segments.
To this end, \method{} combines a Titans$^*$ layer with a sparse Memory Caching mechanism.
The Titans$^*$ layer writes information into an online neural memory through a test-time associative objective, while Memory Caching stores selected intermediate memory states and makes them available to later segments~\citep{sun2024learning,behrouz2024titans,behrouz2026memorycachingrnnsgrowing}.
We now describe each component of \method{} in more detail.

\head{Segment-wise video representation}
Let $X\in\mathbb{R}^{L\times d}$ denote the token sequence entering a denoising block, where $L$ is the number of text and noisy latent video tokens and $d$ is the hidden dimension. We split $X$ into $N$ temporal segments,
$S^{(1)},\ldots,S^{(N)}$, with $S^{(s)}\in\mathbb{R}^{L_s\times d}$ and $\sum_{s=1}^{N}L_s=L$. The resulting sequence decomposition is
\begin{equation}
\label{eq:clio_segments}
X
=
S^{(1)}\Vert S^{(2)}\Vert \cdots \Vert S^{(N)},
\qquad
S^{(s)}
=
\big[\vx^{(s)}_1,\ldots,\vx^{(s)}_{L_s}\big]^\top,
\qquad
\vx^{(s)}_t\in\mathbb{R}^{d}.
\end{equation}
Each segment corresponds to a short temporal chunk of the video and contains the conditioning tokens and latent video tokens associated with that chunk. The segmentation defines the local computation within the sequence block, while the diffusion process still operates on the complete video sequence, so the model denoises all segments jointly rather than generating them as independent clips.

Accordingly, given hidden states $H\in\mathbb{R}^{L\times d}$, we apply self-attention with a block-diagonal mask over the temporal segments.
Let $H^{(s)}\in\mathbb{R}^{L_s\times d}$ denote the rows of $H$ corresponding to segment $s$.
The segment-local attention branch is
\begin{equation}
\label{eq:clio_local_attention}
\begin{aligned}
H_{\mathrm{loc}}
&=
H
+
\operatorname{SegAttn}
\!\left(
\operatorname{LN}(H)
\right),
\\[0.25em]
\operatorname{SegAttn}(H)
&=
\operatorname{Concat}_{s=1}^{N}
\left[
\operatorname{Attn}\!\left(H^{(s)}\right)
\right].
\end{aligned}
\end{equation}
This branch preserves the standard local self-attention computation within each temporal segment. It provides dense token-token interaction inside a segment, while avoiding global attention over all previous tokens in the long video, which is crucial to the scalability of our method. The role of cross-segment communication is assigned to the memory path introduced below.

\head{Titans$^*$ memory}
We first define the online memory update used by \method{}.
The memory is an arbitrary MLP $\M_{\theta}:\mathbb{R}^{d_m}\rightarrow\mathbb{R}^{d_m}$, where the parameters $\theta$ serve as the recurrent state of the layer.
This follows the test-time-training view of recurrent sequence models, in which the hidden state is itself an inner model updated during the forward pass~\citep{sun2023learning,sun2024learning}.
For each token $\vx^{(s)}_t$, the model forms key, value, query, and routing projections in one step as:
\begin{equation}
\label{eq:clio_projections}
\vk^{(s)}_t=\vx^{(s)}_t W_k,\qquad
\vvvv^{(s)}_t=\vx^{(s)}_t W_v,\qquad
\vq^{(s)}_t=\vx^{(s)}_t W_q,\qquad
\vu^{(s)}_t=\vx^{(s)}_t W_u,
\end{equation}
where $W_k,W_v,W_q,W_u\in\mathbb{R}^{d\times d_m}$ and
$\vk^{(s)}_t,\vvvv^{(s)}_t,\vq^{(s)}_t,\vu^{(s)}_t\in\mathbb{R}^{d_m}$.
The memory is then optimized to associate keys with values.
For token $t$ in segment $s$, the inner objective and online readout are
\begin{equation}
\label{eq:clio_gated_ttt}
\begin{aligned}
\ell^{(s)}_t(\theta)
&=
\left\|
\M_{\theta}\!\left(\vk^{(s)}_t\right)
-
\vvvv^{(s)}_t
\right\|_2^2,
\\[0.35em]
\theta^{(s)}_t
&=
(1-\alpha^{(s)}_t)\odot \theta^{(s)}_{t-1}
-
\eta^{(s)}_t
\nabla_{\theta}
\ell^{(s)}_t
\!\left(
\theta^{(s)}_{t-1}
\right),
\\[0.35em]
\vy^{\mathrm{on},(s)}_t
&=
\M_{\theta^{(s)}_t}
\!\left(
\vq^{(s)}_t
\right).
\end{aligned}
\end{equation}
Here $\eta^{(s)}_t$ is a learned inner-loop step size and $\alpha^{(s)}_t\in[0,1]$ is a learned forgetting gate.
We refer to Eq.~\eqref{eq:clio_gated_ttt} as \emph{Titans$^*$} (no-momentum variant of Titan~\citep{behrouz2024titans}).
In this formulation, each write is determined by the current key-value association, while the gate controls how much of the previous memory parameters are retained.

The responsibility of long-range retention is shared between two mechanisms.
The Titans$^*$ memory maintains the current online state, updating it as the video is scanned.
The cache, introduced next, stores intermediate states of this same memory trajectory.
Thus, \method{} does not require the online state alone to preserve all relevant information from the beginning of the video.

\head{Memory Caching of Titans$^*$ states}
We next apply Memory Caching to the Titans$^*$ memory.
After processing a segment, \method{} stores the final memory parameters as a checkpoint.
Before processing segment $s$, the cache contains
\begin{equation}
\label{eq:clio_checkpoint_cache}
\begin{aligned}
\mathcal{C}^{(s)}
&=
\left\{
\left(
\theta^{(i)}_{L_i},
\bar{\vk}^{(i)}
\right)
\right\}_{i=1}^{s-1},
\\[0.35em]
\bar{\vk}^{(i)}
&=
\frac{1}{L_i}
\sum_{t=1}^{L_i}
\vk^{(i)}_t
\in\mathbb{R}^{d_m},
\qquad
\theta^{(s)}_0
=
\theta^{(s-1)}_{L_{s-1}} .
\end{aligned}
\end{equation}
The vector $\bar{\vk}^{(i)}$ is a compact representation of segment $i$ and is used for routing.
The checkpoint $\theta^{(i)}_{L_i}$ is the state of the Titans$^*$ memory after reading segment $i$.
Following the checkpoint view of Memory Caching, these cached states are not independent segment compressors.
They are intermediate states of the same online optimization trajectory~\citep{behrouz2026memorycachingrnnsgrowing}.
Consequently, the latest memory state continues to evolve from segment to segment, while older states remain available as compressed memories of earlier parts of the video.

This design differs from simply increasing the size of a recurrent state.
The online memory is still a fixed-size neural module, but the number of accessible checkpoints grows with the number of segments.
A later token can therefore query the current memory as well as selected earlier checkpoints.
In long videos, this is important because an entity, location, or scene state may become relevant again after many intervening segments.
Rather than requiring such information to survive only through the latest online state, Memory Caching gives the token a direct path to a previous compressed state.

\head{Sparse context-dependent retrieval}
Reading all cached memories would make the retrieval cost grow with the number of previous segments.
We therefore use a sparse, context-dependent retrieval rule inspired by the Sparse Selective Caching variant of Memory Caching and by sparse routing in mixture-of-experts models~\citep{behrouz2026memorycachingrnnsgrowing,shazeer2017outrageously,fedus2022switch}.
For a token in segment $s$, the router scores each previous segment using the token routing vector $\vu^{(s)}_t$ and the cached summary $\bar{\vk}^{(i)}$:
\begin{equation}
\label{eq:clio_router}
\begin{aligned}
r^{(i)}_t
&=
\left\langle
\operatorname{LN}\!\left(\vu^{(s)}_t\right),
\operatorname{LN}\!\left(\bar{\vk}^{(i)}\right)
\right\rangle,
\qquad
i=1,\ldots,s-1,
\\[0.35em]
\mathcal{R}^{(s)}_t
&=
\operatorname{TopK}
\left(
\{r^{(i)}_t\}_{i=1}^{s-1}, k
\right),
\qquad
\mathcal{R}^{(s)}_t\subseteq\{1,\ldots,s-1\}.
\end{aligned}
\end{equation}
The set $\mathcal{R}^{(s)}_t$ contains the indices of cached segments selected for token $\vx^{(s)}_t$.
The model then computes a gated aggregation over the online memory and the selected cached memories:
\begin{equation}
\label{eq:clio_gated_read}
\begin{aligned}
\left[
\gamma^{\mathrm{on}}_t,
\{\gamma^{(i)}_t\}_{i\in\mathcal{R}^{(s)}_t}
\right]
&=
\operatorname{softmax}
\left(
\left[
a^{\mathrm{on}}_t,
\{r^{(i)}_t\}_{i\in\mathcal{R}^{(s)}_t}
\right]
\right),
\\[0.35em]
\vy^{\mathrm{mem},(s)}_t
&=
\gamma^{\mathrm{on}}_t
\M_{\theta^{(s)}_t}
\!\left(
\vq^{(s)}_t
\right)
+
\sum_{i\in\mathcal{R}^{(s)}_t}
\gamma^{(i)}_t
\M_{\theta^{(i)}_{L_i}}
\!\left(
\vq^{(s)}_t
\right).
\end{aligned}
\end{equation}
Here $a^{\mathrm{on}}_t$ is a learned score for the current online memory.
The router determines which cached segments should be read, and the gates determine how strongly each selected memory contributes.
Since the summaries $\bar{\vk}^{(i)}$ are precomputed at segment boundaries, top-$k$ routing can be performed before loading or evaluating the corresponding memory checkpoints.
The retrieval budget is therefore controlled by $k$, rather than by the total number of previous tokens.

\head{Insertion into the diffusion block}
The denoising backbone is non-causal, whereas the Titans$^*$ update scans tokens in an ordered sequence.
Following the bidirectional recurrent construction used for long-video diffusion models with TTT layers, we apply the memory layer once in the forward temporal order and once in the reverse temporal order~\citep{dalal2025oneminute}.
Let $\operatorname{rev}(\cdot)$ reverse the order of temporal segments, and let
$\operatorname{CM}_{\mathrm{titan^*}}(\cdot)$ denote the cached Titans$^*$ operator defined in
Eqs.~\eqref{eq:clio_gated_ttt}--\eqref{eq:clio_gated_read}.
The memory branch is inserted as
\begin{equation}
\label{eq:clio_block}
\begin{aligned}
O^{\rightarrow}
&=
\operatorname{CM}_{\mathrm{titan^*}}
\!\left(
\operatorname{LN}(H_{\mathrm{loc}})
\right),
\\[0.35em]
O^{\leftarrow}
&=
\operatorname{rev}
\left[
\operatorname{CM}_{\mathrm{titan^*}}
\!\left(
\operatorname{rev}
\left(
\operatorname{LN}(H_{\mathrm{loc}})
\right)
\right)
\right],
\\[0.35em]
H_{\mathrm{mem}}
&=
H_{\mathrm{loc}}
+
\sigma(g^{\rightarrow})\odot O^{\rightarrow}
+
\sigma(g^{\leftarrow})\odot O^{\leftarrow},
\\[0.35em]
H_{\mathrm{out}}
&=
H_{\mathrm{mem}}
+
\operatorname{MLP}
\!\left(
\operatorname{LN}(H_{\mathrm{mem}})
\right).
\end{aligned}
\end{equation}
The two scans use the same formulation but separate temporal orders and separate caches.
The vectors $g^{\rightarrow},g^{\leftarrow}\in\mathbb{R}^{d}$ are learned channel-wise gates.
We initialize these gates so that the memory branch has a small contribution at the beginning of fine-tuning.
This keeps the modified model close to the pretrained Diffusion Transformer at initialization, while allowing the memory path to become active during training.

\head{Complexity and implementation}
Let $C=\max_s L_s$ be the maximum segment length and assume $L=NC$ for simplicity.
The segment-local attention branch costs $O(NC^2)$, while full attention over the whole video would cost $O(L^2)$.
The memory branch adds a linear online update and a sparse cache read.
If $C_{\mathrm{upd}}$ denotes the cost of one Titans$^*$ update, $C_{\mathrm{read}}$ denotes the cost of one memory forward pass, and $|\theta_{\M}|$ denotes the number of memory parameters, the block-level cost is
\begin{equation}
\label{eq:clio_complexity}
\begin{aligned}
\operatorname{Time}
&=
O(NC^2)
+
O(L C_{\mathrm{upd}})
+
O(L(k+1)C_{\mathrm{read}}),
\\[0.35em]
\operatorname{Cache}
&=
O(N|\theta_{\M}|+Nd_m).
\end{aligned}
\end{equation}
The parameter $k$ controls the retrieval budget.
When $k=0$, the model uses only the current online memory.
As $k$ increases, the model can read from more cached checkpoints, while still avoiding dense access to every previous token.
This produces a controllable interpolation between a purely online recurrent memory and a growing-memory model with sparse retrieval~\citep{behrouz2026memorycachingrnnsgrowing}.

In practice, the memory update is performed over inner-loop micro-batches, following efficient TTT implementations for long-context video models~\citep{sun2024learning,dalal2025oneminute}.
For a micro-batch $B$ and the memory state $\theta_{B^-}$ before the micro-batch, we use
\begin{equation}
\label{eq:clio_microbatch}
\begin{aligned}
g_B
&=
\frac{1}{|B|}
\sum_{t\in B}
\nabla_{\theta}
\ell_t(\theta_{B^-}),
\\[0.35em]
\theta_B
&=
(1-\bar{\alpha}_B)\odot\theta_{B^-}
-
\bar{\eta}_B g_B .
\end{aligned}
\end{equation}
All tokens in the micro-batch are evaluated in parallel before the memory state is updated.
Because Titans$^*$ removes the momentum accumulator of the full Titan memory, there is no additional recurrence over past surprise states.
The inner MLP memory can therefore be evaluated with batched matrix multiplications, and sparse retrieval ensures that only the selected cached checkpoints are read for each token.
Together, these choices make the memory branch suitable for long-video fine-tuning and inference while retaining a growing set of compressed memories.

\textbf{Backbone video generation model.}
We build \method{} on top of CogVideoX1.5-5B, which is a pretrained text-to-video Diffusion Transformer used as the base short-video generator in our experiments.
The model follows a latent video generation pipeline.
A video VAE maps pixel-space videos into latent video tokens, a text encoder maps the input prompt into conditioning tokens, and the Diffusion Transformer denoises the noisy latent video tokens conditioned on the text.
The final video is decoded from the generated latent representation by the VAE.
We use CogVideoX1.5-5B as an initialization rather than as a fixed black-box generator, allowing the inserted memory modules to be trained together with selected parts of the denoising backbone.


\endgroup

%% file: Refrences.bib
@inproceedings{peebles2023scalable,
  title     = {Scalable Diffusion Models with Transformers},
  author    = {Peebles, William and Xie, Saining},
  booktitle = {Proceedings of the IEEE/CVF International Conference on Computer Vision},
  pages     = {4195--4205},
  year      = {2023}
}

@inproceedings{katharopoulos2020transformers,
  title     = {Transformers are {RNNs}: Fast Autoregressive Transformers with Linear Attention},
  author    = {Katharopoulos, Angelos and Vyas, Apoorv and Pappas, Nikolaos and Fleuret, Fran{\c{c}}ois},
  booktitle = {Proceedings of the 37th International Conference on Machine Learning},
  series    = {Proceedings of Machine Learning Research},
  volume    = {119},
  pages     = {5156--5165},
  publisher = {PMLR},
  year      = {2020}
}

@article{zheng2025locot2v,
  title={LoCoT2V-Bench: Benchmarking Long-Form and Complex Text-to-Video Generation},
  author={Zheng, Xiangqing and Wu, Chengyue and Chen, Kehai and Zhang, Min},
  journal={arXiv preprint arXiv:2510.26412},
  year={2025}
}

@article{huang2025vbench11,
     title={{VBench++}: Comprehensive and Versatile Benchmark Suite for Video Generative Models},
     author={Huang, Ziqi and Zhang, Fan and Xu, Xiaojie and He, Yinan and Yu, Jiashuo and Dong, Ziyue and Ma, Qianli and Chanpaisit, Nattapol and Si, Chenyang and Jiang, Yuming and Wang, Yaohui and Chen, Xinyuan and Chen, Ying-Cong and Wang, Limin and Lin, Dahua and Qiao, Yu and Liu, Ziwei},
     journal={IEEE Transactions on Pattern Analysis and Machine Intelligence}, 
     year={2025},
     doi={10.1109/TPAMI.2025.3633890}
 }

@article{zheng2025vbench2,
     title={{VBench-2.0}: Advancing Video Generation Benchmark Suite for Intrinsic Faithfulness},
     author={Zheng, Dian and Huang, Ziqi and Liu, Hongbo and Zou, Kai and He, Yinan and Zhang, Fan and Zhang, Yuanhan and He, Jingwen and Zheng, Wei-Shi and Qiao, Yu and Liu, Ziwei},
     journal={arXiv preprint arXiv:2503.21755},
     year={2025}
 }

@inproceedings{huang2024vbench,
  title={Vbench: Comprehensive benchmark suite for video generative models},
  author={Huang, Ziqi and He, Yinan and Yu, Jiashuo and Zhang, Fan and Si, Chenyang and Jiang, Yuming and Zhang, Yuanhan and Wu, Tianxing and Jin, Qingyang and Chanpaisit, Nattapol and others},
  booktitle={Proceedings of the IEEE/CVF Conference on Computer Vision and Pattern Recognition},
  pages={21807--21818},
  year={2024}
}

@inproceedings{schlag2021linear,
  title={Linear transformers are secretly fast weight programmers},
  author={Schlag, Imanol and Irie, Kazuki and Schmidhuber, J{\"u}rgen},
  booktitle={International conference on machine learning},
  pages={9355--9366},
  year={2021},
  organization={PMLR}
}

@article{gu2023mamba,
  title         = {Mamba: Linear-Time Sequence Modeling with Selective State Spaces},
  author        = {Gu, Albert and Dao, Tri},
  journal       = {arXiv preprint arXiv:2312.00752},
  year          = {2023},
  eprint        = {2312.00752},
  archivePrefix = {arXiv},
  primaryClass  = {cs.LG}
}

@inproceedings{dao2024transformers,
  title     = {Transformers are {SSMs}: Generalized Models and Efficient Algorithms Through Structured State Space Duality},
  author    = {Dao, Tri and Gu, Albert},
  booktitle = {Proceedings of the 41st International Conference on Machine Learning},
  series    = {Proceedings of Machine Learning Research},
  volume    = {235},
  pages     = {10041--10071},
  publisher = {PMLR},
  year      = {2024}
}

@inproceedings{yang2025gated,
  title     = {Gated Delta Networks: Improving Mamba2 with Delta Rule},
  author    = {Yang, Songlin and Kautz, Jan and Hatamizadeh, Ali},
  booktitle = {The Thirteenth International Conference on Learning Representations},
  year      = {2025},
  url       = {https://openreview.net/forum?id=r8H7xhYPwz}
}

@article{behrouz2024titans,
  title         = {Titans: Learning to Memorize at Test Time},
  author        = {Behrouz, Ali and Zhong, Peilin and Mirrokni, Vahab},
  journal       = {arXiv preprint arXiv:2501.00663},
  year          = {2024},
  eprint        = {2501.00663},
  archivePrefix = {arXiv},
  primaryClass  = {cs.LG}
}

@article{sun2024learning,
  title         = {Learning to (Learn at Test Time): {RNNs} with Expressive Hidden States},
  author        = {Sun, Yu and Li, Xinhao and Dalal, Karan and Xu, Jiarui and Vikram, Arjun and Zhang, Genghan and Dubois, Yann and Chen, Xinlei and Wang, Xiaolong and Koyejo, Sanmi and Hashimoto, Tatsunori and Guestrin, Carlos},
  journal       = {arXiv preprint arXiv:2407.04620},
  year          = {2024},
  eprint        = {2407.04620},
  archivePrefix = {arXiv},
  primaryClass  = {cs.LG}
}

@inproceedings{dalal2025oneminute,
  title     = {One-Minute Video Generation with Test-Time Training},
  author    = {Dalal, Karan and Koceja, Daniel and Hussein, Gashon and Xu, Jiarui and Zhao, Yue and Song, Youjin and Han, Shihao and Cheung, Ka Chun and Kautz, Jan and Guestrin, Carlos and Hashimoto, Tatsunori and Koyejo, Sanmi and Choi, Yejin and Sun, Yu and Wang, Xiaolong},
  booktitle = {Proceedings of the IEEE/CVF Conference on Computer Vision and Pattern Recognition},
  year      = {2025}
}

@article{behrouz2026memorycachingrnnsgrowing,
  title         = {Memory Caching: {RNNs} with Growing Memory},
  author        = {Behrouz, Ali and Li, Zeman and Deng, Yuan and Zhong, Peilin and Razaviyayn, Meisam and Mirrokni, Vahab},
  journal       = {arXiv preprint arXiv:2602.24281},
  year          = {2026},
  eprint        = {2602.24281},
  archivePrefix = {arXiv},
  primaryClass  = {cs.LG}
}

@inproceedings{villegas2023phenaki,
  title={Phenaki: Variable Length Video Generation From Open Domain Textual Description},
  author={Villegas, Ruben and Babaeizadeh, Mohammad and Kindermans, Pieter-Jan and Moraldo, Hernan and Zhang, Han and Saffar, Mohammad Taghi and Castro, Santiago and Kunze, Julius and Erhan, Dumitru},
  booktitle={International Conference on Learning Representations},
  year={2023},
  url={https://openreview.net/forum?id=vOEXS39nOF}
}

@inproceedings{wang2024lingen,
  title={LinGen: Towards High-Resolution Minute-Length Text-to-Video Generation with Linear Computational Complexity},
  author={Wang, Hongjie and Ma, Chih-Yao and Liu, Yen-Cheng and Hou, Ji and Xu, Tao and Wang, Jialiang and Juefei-Xu, Felix and Luo, Yaqao and Zhang, Peizhao and Hou, Tingbo and Vajda, Peter and Jha, Niraj K. and Dai, Xiaoliang},
  booktitle={Proceedings of the IEEE/CVF Conference on Computer Vision and Pattern Recognition},
  year={2025}
}

@inproceedings{yang2025cogvideox,
  title={CogVideoX: Text-to-Video Diffusion Models with An Expert Transformer},
  author={Yang, Zhuoyi and Teng, Jiayan and Zheng, Wendi and Ding, Ming and Huang, Shiyu and Xu, Jiazheng and Yang, Yuanming and Hong, Wenyi and Zhang, Xiaohan and Feng, Guanyu and Yin, Da and Zhang, Yuxuan and Wang, Weihan and Cheng, Yean and Xu, Bin and Gu, Xiaotao and Dong, Yuxiao and Tang, Jie},
  booktitle={International Conference on Learning Representations},
  year={2025},
  eprint={2408.06072},
  archivePrefix={arXiv},
  primaryClass={cs.CV}
}

@inproceedings{yang2024parallelizing,
  title     = {Parallelizing Linear Transformers with the Delta Rule over Sequence Length},
  author    = {Yang, Songlin and Wang, Bailin and Zhang, Yu and Shen, Yikang and Kim, Yoon},
  booktitle = {Advances in Neural Information Processing Systems},
  volume    = {37},
  pages     = {115491--115522},
  year      = {2024}
}

@article{polyak2024moviegen,
  title         = {Movie Gen: A Cast of Media Foundation Models},
  author        = {Polyak, Adam and Zohar, Amit and Brown, Andrew and Tjandra, Andros and Sinha, Animesh and Lee, Ann and Vyas, Apoorv and Shi, Bowen and Ma, Chih-Yao and Chuang, Ching-Yao and others},
  journal       = {arXiv preprint arXiv:2410.13720},
  year          = {2024},
  eprint        = {2410.13720},
  archivePrefix = {arXiv},
  primaryClass  = {cs.CV}
}

@article{bartal2024lumiere,
  title         = {Lumiere: A Space-Time Diffusion Model for Video Generation},
  author        = {Bar-Tal, Omer and Chefer, Hila and Tov, Omer and Herrmann, Charles and Paiss, Roni and Zada, Shiran and Ephrat, Ariel and Hur, Junhwa and Liu, Guanghui and Raj, Amit and Li, Yuanzhen and Rubinstein, Michael and Michaeli, Tomer and Wang, Oliver and Sun, Deqing and Dekel, Tali and Mosseri, Inbar},
  journal       = {arXiv preprint arXiv:2401.12945},
  year          = {2024},
  eprint        = {2401.12945},
  archivePrefix = {arXiv},
  primaryClass  = {cs.CV}
}

@inproceedings{kondratyuk2024videopoet,
  title     = {VideoPoet: A Large Language Model for Zero-Shot Video Generation},
  author    = {Kondratyuk, Dan and Yu, Lijun and Gu, Xiuye and Lezama, Jos{\'e} and Huang, Jonathan and Schindler, Grant and Hornung, Rachel and Birodkar, Vighnesh and Yan, Jimmy and Chiu, Ming-Chang and Somandepalli, Krishna and Akbari, Hassan and Alon, Yair and Cheng, Yong and Dillon, Joshua V. and Gupta, Agrim and Hahn, Meera and Hauth, Anja and Hendon, David and Martinez, Alonso and Minnen, David and Sirotenko, Mikhail and Sohn, Kihyuk and Yang, Xuan and Adam, Hartwig and Yang, Ming-Hsuan and Essa, Irfan and Wang, Huisheng and Ross, David A. and Seybold, Bryan and Jiang, Lu},
  booktitle = {Proceedings of the 41st International Conference on Machine Learning},
  year      = {2024},
  eprint    = {2312.14125},
  archivePrefix = {arXiv},
  primaryClass  = {cs.CV}
}

@article{henschel2024streamingt2v,
  title         = {StreamingT2V: Consistent, Dynamic, and Extendable Long Video Generation from Text},
  author        = {Henschel, Roberto and Khachatryan, Levon and Hayrapetyan, Daniil and Poghosyan, Hayk and Tadevosyan, Vahram and Wang, Zhangyang and Navasardyan, Shant and Shi, Humphrey},
  journal       = {arXiv preprint arXiv:2403.14773},
  year          = {2024},
  eprint        = {2403.14773},
  archivePrefix = {arXiv},
  primaryClass  = {cs.CV}
}

@article{guo2025lct,
  title         = {Long Context Tuning for Video Generation},
  author        = {Guo, Yuwei and Yang, Ceyuan and Yang, Ziyan and Ma, Zhibei and Lin, Zhijie and Yang, Zhenheng and Lin, Dahua and Jiang, Lu},
  journal       = {arXiv preprint arXiv:2503.10589},
  year          = {2025},
  eprint        = {2503.10589},
  archivePrefix = {arXiv},
  primaryClass  = {cs.CV}
}

@article{zhang2025sta,
  title         = {Fast Video Generation with Sliding Tile Attention},
  author        = {Zhang, Peiyuan and Chen, Yongqi and Su, Runlong and Ding, Hangliang and Stoica, Ion and Liu, Zhengzhong and Zhang, Hao},
  journal       = {arXiv preprint arXiv:2502.04507},
  year          = {2025},
  eprint        = {2502.04507},
  archivePrefix = {arXiv},
  primaryClass  = {cs.CV}
}

@article{ding2025efficientvdit,
  title         = {Efficient-vDiT: Efficient Video Diffusion Transformers With Attention Tile},
  author        = {Ding, Hangliang and Li, Dacheng and Su, Runlong and Zhang, Peiyuan and Deng, Zhijie and Stoica, Ion and Zhang, Hao},
  journal       = {arXiv preprint arXiv:2502.06155},
  year          = {2025},
  eprint        = {2502.06155},
  archivePrefix = {arXiv},
  primaryClass  = {cs.CV}
}

@inproceedings{xi2025sparsevideogen,
  title     = {Sparse Video-Gen: Accelerating Video Diffusion Transformers with Spatial-Temporal Sparsity},
  author    = {Xi, Haocheng and Yang, Shuo and Zhao, Yilong and Xu, Chenfeng and Li, Muyang and Li, Xiuyu and Lin, Yujun and Cai, Han and Zhang, Jintao and Li, Dacheng and Chen, Jianfei and Stoica, Ion and Keutzer, Kurt and Han, Song},
  booktitle = {Proceedings of the 42nd International Conference on Machine Learning},
  series    = {Proceedings of Machine Learning Research},
  volume    = {267},
  pages     = {68208--68224},
  publisher = {PMLR},
  year      = {2025}
}

@article{sun2023learning,
  title         = {Learning to (Learn at Test Time)},
  author        = {Sun, Yu and Li, Xinhao and Dalal, Karan and Hsu, Chloe and Koyejo, Sanmi and Guestrin, Carlos and Wang, Xiaolong and Hashimoto, Tatsunori and Chen, Xinlei},
  journal       = {arXiv preprint arXiv:2310.13807},
  year          = {2023},
  eprint        = {2310.13807},
  archivePrefix = {arXiv},
  primaryClass  = {cs.LG}
}

@article{shazeer2017outrageously,
  title         = {Outrageously Large Neural Networks: The Sparsely-Gated Mixture-of-Experts Layer},
  author        = {Shazeer, Noam and Mirhoseini, Azalia and Maziarz, Krzysztof and Davis, Andy and Le, Quoc and Hinton, Geoffrey and Dean, Jeff},
  journal       = {arXiv preprint arXiv:1701.06538},
  year          = {2017},
  eprint        = {1701.06538},
  archivePrefix = {arXiv},
  primaryClass  = {cs.LG}
}

@article{fedus2022switch,
  title   = {Switch Transformers: Scaling to Trillion Parameter Models with Simple and Efficient Sparsity},
  author  = {Fedus, William and Zoph, Barret and Shazeer, Noam},
  journal = {Journal of Machine Learning Research},
  volume  = {23},
  number  = {120},
  pages   = {1--39},
  year    = {2022}
}

@inproceedings{srivastava2015unsupervised,
  title     = {Unsupervised Learning of Video Representations using {LSTM}s},
  author    = {Srivastava, Nitish and Mansimov, Elman and Salakhutdinov, Ruslan},
  booktitle = {Proceedings of the 32nd International Conference on Machine Learning},
  series    = {Proceedings of Machine Learning Research},
  volume    = {37},
  pages     = {843--852},
  publisher = {PMLR},
  year      = {2015}
}

@inproceedings{shi2015convolutional,
  title     = {Convolutional {LSTM} Network: A Machine Learning Approach for Precipitation Nowcasting},
  author    = {Shi, Xingjian and Chen, Zhourong and Wang, Hao and Yeung, Dit-Yan and Wong, Wai-kin and Woo, Wang-chun},
  booktitle = {Advances in Neural Information Processing Systems},
  volume    = {28},
  pages     = {802--810},
  year      = {2015}
}

@inproceedings{villegas2017decomposing,
  title     = {Decomposing Motion and Content for Natural Video Sequence Prediction},
  author    = {Villegas, Ruben and Yang, Jimei and Hong, Seunghoon and Lin, Xunyu and Lee, Honglak},
  booktitle = {International Conference on Learning Representations},
  year      = {2017}
}

@inproceedings{wang2017predrnn,
  title     = {{PredRNN}: Recurrent Neural Networks for Predictive Learning using Spatiotemporal {LSTM}s},
  author    = {Wang, Yunbo and Long, Mingsheng and Wang, Jianmin and Gao, Zhifeng and Yu, Philip S.},
  booktitle = {Advances in Neural Information Processing Systems},
  volume    = {30},
  year      = {2017}
}

@inproceedings{tulyakov2018mocogan,
  title     = {{MoCoGAN}: Decomposing Motion and Content for Video Generation},
  author    = {Tulyakov, Sergey and Liu, Ming-Yu and Yang, Xiaodong and Kautz, Jan},
  booktitle = {Proceedings of the IEEE Conference on Computer Vision and Pattern Recognition},
  pages     = {1526--1535},
  year      = {2018}
}

@inproceedings{wang2018predrnn,
  title     = {{PredRNN}++: Towards A Resolution of the Deep-in-Time Dilemma in Spatiotemporal Predictive Learning},
  author    = {Wang, Yunbo and Gao, Zhifeng and Long, Mingsheng and Wang, Jianmin and Yu, Philip S.},
  booktitle = {Proceedings of the 35th International Conference on Machine Learning},
  series    = {Proceedings of Machine Learning Research},
  volume    = {80},
  pages     = {5123--5132},
  publisher = {PMLR},
  year      = {2018}
}

@inproceedings{wang2019eidetic,
  title     = {Eidetic 3D {LSTM}: A Model for Video Prediction and Beyond},
  author    = {Wang, Yunbo and Jiang, Lu and Yang, Ming-Hsuan and Li, Li-Jia and Long, Mingsheng and Li, Fei-Fei},
  booktitle = {International Conference on Learning Representations},
  year      = {2019}
}

@misc{brooks2024video,
  title        = {Video Generation Models as World Simulators},
  author       = {Brooks, Tim and Peebles, Bill and Holmes, Connor and DePue, Will and Guo, Yufei and Jing, Li and Schnurr, David and Taylor, Joe and Luhman, Troy and Luhman, Eric and Ng, Clarence and Wang, Ricky and Ramesh, Aditya},
  year         = {2024},
  howpublished = {\url{https://openai.com/research/video-generation-models-as-world-simulators}},
  note         = {Technical report}
}

@article{yang2025longlive,
  title         = {LongLive: Real-time Interactive Long Video Generation},
  author        = {Yang, Shuai and Huang, Wei and Chu, Ruihang and Xiao, Yicheng and Zhao, Yuyang and Wang, Xianbang and Li, Muyang and Xie, Enze and Chen, Ying-Cong and Lu, Yao and Han, Song and Chen, Yukang},
  journal       = {arXiv preprint arXiv:2509.22622},
  year          = {2025},
  eprint        = {2509.22622},
  archivePrefix = {arXiv},
  primaryClass  = {cs.CV}
}

@article{cai2025mixture,
  title         = {Mixture of Contexts for Long Video Generation},
  author        = {Cai, Shengqu and Yang, Ceyuan and Zhang, Lvmin and Guo, Yuwei and Xiao, Junfei and Yang, Ziyan and Xu, Yinghao and Yang, Zhenheng and Yuille, Alan and Guibas, Leonidas J. and Agrawala, Maneesh and Jiang, Lu and Wetzstein, Gordon},
  journal       = {arXiv preprint arXiv:2508.21058},
  year          = {2025},
  eprint        = {2508.21058},
  archivePrefix = {arXiv},
  primaryClass  = {cs.CV}
}

@article{jia2025moga,
  title         = {{MoGA}: Mixture-of-Groups Attention for End-to-End Long Video Generation},
  author        = {Jia, Weinan and Lu, Yuning and Huang, Mengqi and Wang, Hualiang and Huang, Binyuan and Chen, Nan and Liu, Mu and Jiang, Jidong and Mao, Zhendong},
  journal       = {arXiv preprint arXiv:2510.18692},
  year          = {2025},
  eprint        = {2510.18692},
  archivePrefix = {arXiv},
  primaryClass  = {cs.CV}
}

@article{atzmon2024multishot,
  title={Multi-Shot Character Consistency for Text-to-Video Generation},
  author={Atzmon, Yuval and Gal, Rinon and Tewel, Yoad and Kasten, Yoni and Chechik, Gal},
  journal={arXiv preprint arXiv:2412.07750},
  year={2024}
}

@article{kara2025shotadapter,
  title={ShotAdapter: Text-to-Multi-Shot Video Generation with Diffusion Models},
  author={Kara, Ozgur and Singh, Krishna Kumar and Liu, Feng and Ceylan, Duygu and Rehg, James M. and Hinz, Tobias},
  journal={arXiv preprint arXiv:2505.07652},
  year={2025}
}

@inproceedings{ba2016fastweights,
  title={Using Fast Weights to Attend to the Recent Past},
  author={Ba, Jimmy and Hinton, Geoffrey E. and Mnih, Volodymyr and Leibo, Joel Z. and Ionescu, Catalin},
  booktitle={Advances in Neural Information Processing Systems},
  volume={29},
  pages={4331--4339},
  year={2016}
}

@inproceedings{irie2022srwm,
  title={A Modern Self-Referential Weight Matrix That Learns to Modify Itself},
  author={Irie, Kazuki and Schlag, Imanol and Csord{\'a}s, R{\'o}bert and Schmidhuber, J{\"u}rgen},
  booktitle={Proceedings of the 39th International Conference on Machine Learning},
  pages={9660--9677},
  year={2022},
  volume={162},
  series={Proceedings of Machine Learning Research},
  publisher={PMLR}
}

@article{wang2025testtimeregression,
  title={Test-Time Regression: A Unifying Framework for Designing Sequence Models with Associative Memory},
  author={Wang, Ke Alexander and Shi, Jiaxin and Fox, Emily B.},
  journal={arXiv preprint arXiv:2501.12352},
  year={2025}
}
